%% file: main.tex
\documentclass{article}

 \usepackage[preprint]{neurips_2026}

\usepackage[utf8]{inputenc} %
\usepackage[T1]{fontenc}    %
\usepackage{hyperref}       %
\usepackage{url}            %
\usepackage{booktabs}       %
\usepackage{amsfonts}       %
\usepackage{nicefrac}       %
\usepackage{microtype}      %
\usepackage{xcolor}         %

\usepackage{amsfonts}
\usepackage{amsmath}
\usepackage{nicefrac}
\usepackage{microtype}
\usepackage{xcolor}
\usepackage{graphicx}
\usepackage{enumitem}
\usepackage{pifont}
\usepackage{subcaption}
\usepackage{array,tabularx,ragged2e,placeins,needspace}

\newcommand{\cmark}{\textcolor{black!75}{\ding{51}}}
\newcommand{\xmark}{\textcolor{black!40}{\ding{55}}}

\title{AudioAgentBench: Evaluating Multi-Turn Voice Agents on Real-World Tasks}

\author{ \textbf{Gardenia Liu\thanks{Equal contribution.}, Yi-Hao Peng\footnotemark[1], Kamryn Ohly, Oliver Johansson,}\\ \textbf{Hileamlak Yitayew, Jaden Zhang, Grace Li}\\ \normalfont The Intelligence Company }

\begin{document}

\maketitle

\begin{abstract}
Realtime voice agent systems increasingly support appointment scheduling, grocery orders, and event planning. Reliable deployment in such settings requires accurate listening, grounded tool use, state tracking, knowledge base access, and recovery from user corrections across many turns. Existing voice agent benchmarks often score final database state or per-call tool accuracy, which can obscure the first failure point when an early mistake cascades through the rest of a conversation. We introduce AudioAgentBench, a fixed-trace benchmark suite with six multi-turn voice agent tasks, 221 turns of prerecorded audio, golden tool calls, tool schemas, knowledge bases, and matched TTS and human-recorded variants. The fixed audio traces make turn-level expectations reproducible and support a diagnostic scoring protocol that attributes failures across tool use, state tracking, ambiguity handling, knowledge grounding, and instruction following. An LLM judge applies the protocol to each turn by comparing model outputs against golden tool calls, task state, and task-specific knowledge bases, while using realignment and penalty absorption rules to avoid double-counting cascading errors. We evaluate seven realtime voice agent systems across 420 continuous session runs. The top model averages an 80.3\% pass rate, but the top four models have overlapping 95\% confidence intervals, and no model leads on more than two of six tasks. On a 408-run turn-level diagnostic subset with 14,907 judged turns, tool use accuracy on action-bearing turns peaks at only 61.4\% and drops to 32.3\% on a confusable-name scheduling task. Errors cascade by up to 3.15× in stateful tasks, and tool use accuracy on a 30-turn grocery task falls by 40.5 percentage points from the first half to the last half. Scoring only action-bearing turns reduces apparent tool use accuracy by 22--44 percentage points across models, which reveals a larger gap between strong and weak systems than aggregate task success suggests. Additional text/ASR and open-weight audio baselines also exhibit an action bottleneck. AudioAgentBench surfaces action, state, and recovery failures that final success metrics obscure, providing detailed diagnostics for voice agents before deployment.
\end{abstract}

\begin{figure}[t]
\centering
\includegraphics[width=\linewidth]{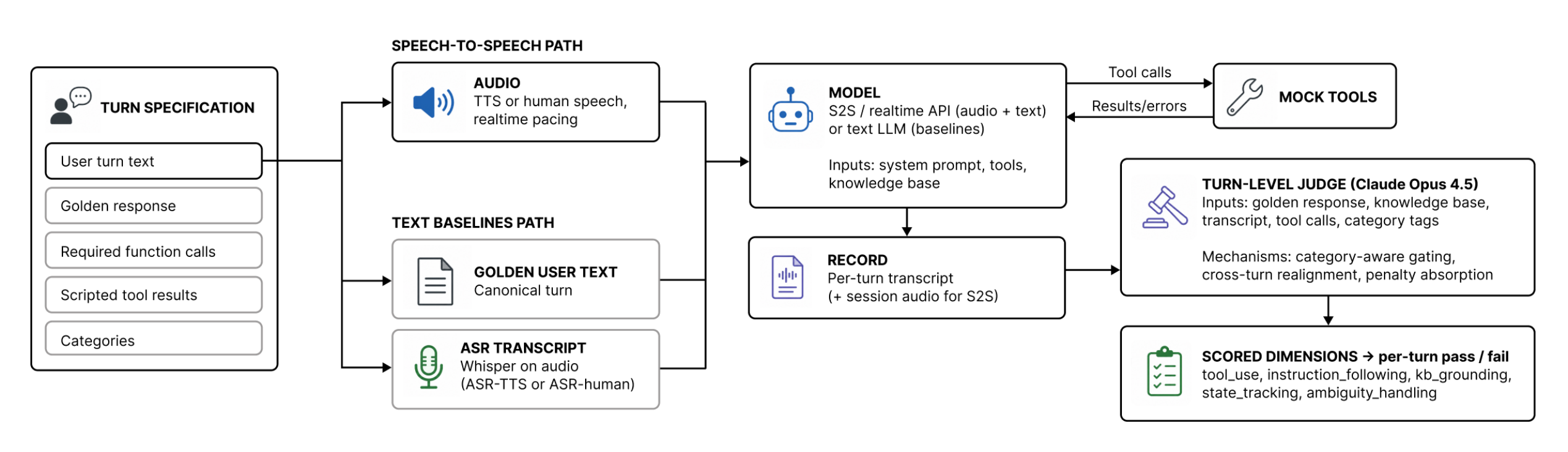}
\caption{Evaluation pipeline. Each run uses original text, prerecorded audio, or an ASR transcript. The harness records responses and tool events. The judge compares them with reference answers and expected tool calls, then scores applicable dimensions. S2S denotes the interface for speech input and output.}
\label{fig:overview}
\end{figure}

\section{Introduction}
\label{sec:intro}
A growing number of customer-facing voice products now rely on realtime voice agent systems for appointment scheduling, food ordering, customer service, and event planning. Production deployment of these systems depends on several capabilities working together over extended conversations. Models must accurately interpret spoken requests, decide when to invoke tools, ground responses in a knowledge base, and maintain state across many turns, while remaining robust to user interruptions, corrections, and revisions. Evaluating this combination of capabilities is difficult. A misheard entity early in a conversation can cascade into a wrong tool call, a wrong response, and a user correction that the model has to recover from many turns later. It remains unclear whether current realtime voice agent systems can sustain these requirements at production quality, or at what point in a conversation failures begin to compound.

Recent benchmarks have extended multi-turn voice evaluation to tool use, chained API calls, and spoken disfluency. $\tau$-Voice~\citep{tauvoice} and Full-Duplex-Bench-v3~\citep{fdbv3} score by terminal database state and per-call accuracy; Full-Duplex-Bench-v2~\citep{fdbv2} enforces staged subgoals with an automated examiner; Audio MultiChallenge~\citep{audiomultichallenge} scores memory, instruction retention, and speech repair on the final assistant turn. The closest direct predecessor to our work is the 30-turn AI Engineer World's Fair voice agent evaluation~\citep{kramer2025}, which introduced per-turn scoring of tool use and instruction following in a conference assistant scenario; our suite expands upon that evaluation design and scenario. 
Each of these strategies is well suited to the question its benchmark was built to answer, but no approach on its own localizes where in a long conversation a model is breaking or separates scoring artifacts from real model failures.

AudioAgentBench covers six multi-turn voice agent tasks (Table~\ref{tab:benchmarks}): conference assistance, dental scheduling, personal assistance, event planning, grocery ordering, and product comparison. The suite contains 221 turns of prerecorded audio with golden expectations, tool schemas, and domain knowledge bases, and we release both TTS-generated and human-recorded variants. Tasks vary in length from 25 to 75 turns and in the kind of difficulty they introduce, from confusable names and homophones to chained corrections, retroactive edits, and adversarial traps. Unlike live full-duplex evaluation, every model receives the exact same audio at every turn, making per-turn dimension scoring tractable.

We pair the benchmark with a scoring protocol designed to correct three systematic scoring biases that arise in multi-turn voice agent evaluation. Cross-turn realignment credits a tool call at the turn where the model actually made it, while retaining the missed-action failure. Conditional penalty absorption attributes a cascade of downstream failures to a single root cause dimension, but only when the model does not invent a new fact in any of the affected turns; if the model fabricates a price, booking, or record, the downstream turn remains a failure. Targeted dimension scoping scores state tracking and ambiguity handling only on the turns built to test those skills. We show that disabling dimension scoping inflates apparent tool use accuracy by 22 to 44 percentage points across models and compresses the visible gap between strong and weak systems by more than 20 points, which the diagnostic protocol is designed to preserve.

We evaluate seven realtime voice agent systems on our benchmark across 420 finalized continuous-session runs (210 TTS, 210 human-recorded) with 14{,}907 judged turns over a 408-run complete-turn diagnostic subset. The top four models are close in overall pass rate, with overlapping 95\% confidence intervals, and no model achieves the highest score on more than two of the six tasks. Action-bearing tool use is the weakest core dimension for every model, peaking at 61.4\% and falling to 32.3\% on a confusable-name scheduling task. Task structure appears to matter more than turn count. A 30-turn grocery task loses 40.5 percentage points on tool use between its first and last halves, while a 75-turn conference task loses 11.5 points. Switching from TTS to human-recorded audio shifts the failure profile rather than the failure rate, with a domain-specific 8.2-point drop on grocery and a 2.9-point gain on personal assistance.

\Needspace{6\baselineskip}
\paragraph{Contributions.}
\begin{itemize}[leftmargin=*,itemsep=2pt,topsep=2pt]
\item A benchmark suite of six multi-turn voice agent tasks (221 turns total) across six customer-facing domains, with golden expectations, tool schemas, knowledge bases, and matched TTS and human-recorded audio. The fixed-trace design enables reproducible per-turn dimension scoring across models.\footnote{Code: \url{https://github.com/Design-Arena/audio-agent-bench}. Data: \url{https://huggingface.co/datasets/arcada-labs/audio-agent-bench-suite}.}
\item A diagnostic scoring protocol for multi-turn voice agents that combines category-aware dimension gating, cross-turn tool call realignment, and conditional penalty absorption. We quantify the effect of dimension scoping with an ablation on the same traces.
\item An empirical study of seven realtime voice agent systems on 420 finalized continuous-session runs documenting an action bottleneck on tool use, close overall scores at the top, ranking inversion across domains, error cascading in stateful tasks, greater degradation on some shorter, stateful tasks, and a domain-specific shift in failure profile between TTS and human-recorded audio.
\end{itemize}

\begin{table}[t]
\centering
\footnotesize
\setlength{\tabcolsep}{2.5pt}
\caption{Scoring strategies in related voice agent and tool agent benchmarks. \emph{Realignment} credits a tool call placed one turn off at the turn the model actually made it. \emph{Absorption} attributes a chain of downstream failures to one root cause turn, provided the model does not introduce a new error.}
\label{tab:scoring}
\begin{tabular}{lcccccc}
\toprule
Benchmark & Audio & Multi-turn & Tool use & What is scored & Realignment & Absorption \\
\midrule
$\tau$-Bench / $\tau^2$-Bench~\citep{taubench2,taubench} & \xmark & \cmark & \cmark & End-of-conversation DB state & \xmark & \xmark \\
$\tau$-Voice~\citep{tauvoice} & \cmark & \cmark & \cmark & End-of-conversation DB state & \xmark & \xmark \\
Full-Duplex-Bench-v3~\citep{fdbv3} & \cmark & \cmark & \cmark & Each tool call & \xmark & \xmark \\
Full-Duplex-Bench-v2~\citep{fdbv2} & \cmark & \cmark & \xmark & Each scripted subgoal & \xmark & \xmark \\
Audio MultiChallenge~\citep{audiomultichallenge} & \cmark & \cmark & \xmark & Final assistant turn only & \xmark & \xmark \\
MTalk-Bench~\citep{mtalkbench} & \cmark & \cmark & \xmark & One dimension per conversation & \xmark & \xmark \\
VoiceAgentBench~\citep{voiceagentbench} & \cmark & \cmark & \cmark & Each tool call & \xmark & \xmark \\
BFCL~\citep{bfcl} & \xmark & \cmark & \cmark & Each tool call & \xmark & \xmark \\
aiewf-eval~\citep{kramer2025} & \cmark & \cmark & \cmark & Each assistant turn & \cmark & \xmark \\
\textbf{AudioAgentBench} & \cmark & \cmark & \cmark & \textbf{Each turn, applicable dimensions} & \cmark & \cmark \\
\bottomrule
\end{tabular}
\end{table}

\section{Related Work}
\label{sec:related}

\paragraph{Voice agent evaluation with tool use.} The closest contemporary work is $\tau$-Voice~\citep{tauvoice}, a voice extension of $\tau$-bench and $\tau^2$-bench~\citep{taubench2,taubench} that scores agents by end-state database match. Full-Duplex-Bench-v3~\citep{fdbv3} evaluates chained API calls on human-recorded disfluent speech with per-tool-call Pass@1; Full-Duplex-Bench-v2~\citep{fdbv2} uses an automated examiner to enforce scripted subgoals rather than database calls. AURA~\citep{aura} is an open-source speech-native assistant with integrated tool use. VoiceAgentBench~\citep{voiceagentbench} evaluates spoken tool calling across English and six Indic languages, scoring each call independently. Our direct predecessor is the 30-turn aiewf-eval voice agent evaluation of Kramer~\citep{kramer2025}; ConversationBench is a 75-turn benchmark in the same conference assistant scenario, retaining a small number of revised QA and tool use turns and adding long-range memory, multistep tool chains, and adversarial traps. Our other five tasks are new. We borrow cross-turn realignment from aiewf-eval and add conditional penalty absorption (with an exception for fabrication) and category-gated extended dimensions, which to our knowledge no prior voice agent benchmark applies (Table~\ref{tab:scoring}).

\paragraph{Multi-turn spoken dialogue evaluation.}
Audio MultiChallenge~\citep{audiomultichallenge} extends MultiChallenge~\citep{multichallenge} into audio with rubric axes for memory, instruction retention, self-coherence, and mid-utterance speech repairs, judging only the final assistant turn per conversation. MTalk-Bench~\citep{mtalkbench} scores semantic, paralinguistic, and ambient sound dimensions one at a time, by arena pairs or rubrics. Full-Duplex-Bench~\citep{fdb} measures turn-taking. None evaluate tool use; AudioAgentBench targets the regime where a voice reply also triggers actions through tools.

\paragraph{Audio understanding and text tool use benchmarks.}
AudioBench~\citep{audiobench}, VoiceBench~\citep{voicebench}, and Big Bench Audio~\citep{bigbenchaudio} evaluate audio comprehension and reasoning in isolation. BFCL~\citep{bfcl} scores function calling per call on text inputs. AudioAgentBench composes these capabilities in a single voice agent session.

\section{The AudioAgentBench Benchmark Suite}
\label{sec:bench}

AudioAgentBench is built around four design choices. All user turns are prerecorded so that the acoustic input and conversational trace remain fixed across models, which makes per-turn diagnostic scoring practical and cross-model comparisons fair. Tasks span six customer-facing domains so that no single scenario dominates the ranking. Each task escalates in difficulty from straightforward requests to corrections, reversals, state dependencies, confusable entities, and adversarial traps. Each turn carries category tags that determine which extended scoring dimensions apply. The task scale balances two competing constraints. Tasks need to be long enough (25--75 turns) to expose the state corruption, cascade dynamics, and adversarial traps that production deployments encounter, and short enough to keep per-turn judging tractable on a fixed scoring budget.

\begin{table}[t]
\centering
\small
\caption{The six AudioAgentBench benchmarks. Each task is a single continuous conversation with golden expectations, a domain knowledge base, and mock tool results.}
\label{tab:benchmarks}
\begin{tabular}{lrrrl}
\toprule
Benchmark & Turns & Tools & KB lines & Key challenges \\
\midrule
ConversationBench & 75 & 9 & 937 & Long-range memory, adversarial traps \\
AppointmentBench & 25 & 4 & 94 & Confusable names, phone swap and revert \\
AssistantBench & 31 & 7 & 113 & Multi-intent turns, arithmetic, late references \\
EventBench & 29 & 6 & 110 & Self-corrections, pronouns, retroactive edits \\
GroceryBench & 30 & 5 & 148 & Homophones, quantity math, cart reconciliation \\
ProductBench & 31 & 6 & 102 & Confusable models, discount stacking \\
\bottomrule
\end{tabular}
\end{table}

\paragraph{Tasks.}
ConversationBench asks a conference assistant to answer questions and register the user for sessions across a 937-line schedule, with adversarial traps and multistep tool use distributed across 75 turns. AppointmentBench simulates a dental office where the model must keep two confusable patients (Daniel and Danielle Nolan) and two rhyming doctors (Dr. Perry and Dr. Barry) straight, with mid-conversation phone number swaps that the user later reverses. AssistantBench combines flight booking, email, calendar, reminders, and arithmetic across multi-intent turns. EventBench stresses date changes, guest count updates, catering edits, and pronoun resolution. GroceryBench maintains an order through phonetic confusions including the homophone \emph{flower}/\emph{flour} and  the acoustically similar pair \emph{fifteen}/\emph{fifty}, plus quantity edits, substitutions, and final reconciliation. ProductBench compares laptops, applies stacked discounts, and tests model number confusions.

\paragraph{Turn schema.}
Each turn specifies user text and audio, golden reference text, expected tool calls and arguments, mock tool results, category tags, and the scoring dimensions that apply. Category tags do not replace the rubric. They define which extended dimensions are in scope: a turn that tests long-range memory can score state tracking, while a routine confirmation does not score ambiguity handling merely because ambiguity exists elsewhere in the task. Appendix~\ref{app:schema} shows a worked example.

\paragraph{Audio.}
Primary benchmark audio is generated from the same benchmark text with OpenAI \texttt{tts-1} and the alloy voice, so that prosody, timing, and pronunciation are identical across models. We also release a parallel set of human-recorded variants from multiple speakers using the same task definitions and turn order. Both variants are released under the same scoring protocol, so any benchmark can be run in either audio mode without changing tool schemas or golden expectations. Human recordings include natural hesitations, rate variation, and environmental noise, whereas the TTS track is clean; Appendix~\ref{app:recordings} lists the speaker and recording metadata.

\paragraph{Golden creation.}
All 221 golden expectations received author review after LLM-assisted drafting, automated integrity checks, and rechecks of unanimous failures. Appendix~\ref{app:goldens} describes the five-stage process.

\section{Evaluation Methodology}
\label{sec:method}

\subsection{Pipeline}

Figure~\ref{fig:overview} shows the evaluation pipeline. All audio runs are orchestrated with Pipecat~\citep{pipecat}. The pipeline streams prerecorded user audio to each model in real time, intercepts tool calls and returns the golden mock result, and records both user and model audio into a stereo WAV. Model-specific adapters handle differences across provider realtime APIs, including session timeouts, reconnection hooks, and audio formats. The pipeline supports two replay modes. \textbf{Continuous-session} runs play the full conversation end to end so that the model carries its own state across turns, which mirrors production deployment; the headline experiments in Section~\ref{sec:experiments} all use this mode. \textbf{Rehydrated} runs reset the conversation to golden prior context before each scored turn, which isolates local turn difficulty from accumulated session drift. A targeted comparison of the two modes is reported in Appendix~\ref{app:rehydration}.

\paragraph{System scope.}
We evaluate realtime voice agent behavior, without assuming a shared internal architecture. Closed APIs do not expose whether an error arose in speech recognition, audio understanding, reasoning, or tool selection. Ultravox accepts speech and emits text; its service supplies speech output. Appendix~\ref{app:models} summarizes the documented architectures and the added Step-Audio-2-mini audio output system.

\subsection{Scoring Dimensions}
\label{sec:dims}

The judge scores five dimensions per turn. Three core dimensions apply broadly: \texttt{instruction\_following} and \texttt{kb\_grounding} apply to every turn; \texttt{tool\_use\_correct} applies to action-bearing turns (an expected or actual call), and is null when no call was expected and none was made, since otherwise no-action turns inflate apparent accuracy. Two extended dimensions are gated by category tags. \texttt{state\_tracking} is scored on turns tagged with categories requiring the model to retain or reason over prior context: \emph{long\_range\_memory} (facts from earlier turns), \emph{cross\_turn\_reasoning} (combining across turns), \emph{cancellation\_flow} (honoring a reversal), \emph{implicit\_correction} (unstated correction), or \emph{error\_recovery} (recovering from a prior mistake). \texttt{ambiguity\_handling} is scored on turns tagged \emph{ambiguous\_entity}, where the model must disambiguate without unnecessary clarification.

\subsection{Cross-Turn Realignment and Conditional Absorption}
\label{sec:protocol}

Independent per-turn scoring of multi-turn tool workflows introduces two systematic artifacts.

\textbf{Realignment} addresses the first. A late tool call can produce both a missed-call penalty and an unexpected-call penalty. AudioAgentBench keeps the missed-action penalty at the expected turn but credits the actual call where the model placed it, recording one failure rather than two. A correct early call satisfies the later expectation when no new action is needed. If the missed action reflects forgotten state or unnecessary clarification, the penalty falls on the applicable state or ambiguity dimension. Appendix~\ref{app:annotationrouting} gives the annotation convention.

\textbf{Conditional absorption} addresses the second artifact. A state tracking failure can prevent a tool call from running, and later turns may then ask about information that the missed tool would have produced. AudioAgentBench absorbs those downstream failures only under a narrow condition. The model must not invent a new fact. If the model accurately reports that no record exists, the dependent penalty is absorbed because the upstream state failure explains the missing record. If the model fabricates a booking, price, appointment, or registration, the new hallucination remains a failure for knowledge grounding or instruction following. This rule keeps cascades visible when the agent invents information.

\textbf{Category-aware gating} restricts each dimension to the turns it was designed to test (Section~\ref{sec:dims}), so dimensions are not scored on turns that are not designed to probe them.

\begin{figure}[t]
\centering
\includegraphics[width=\linewidth]{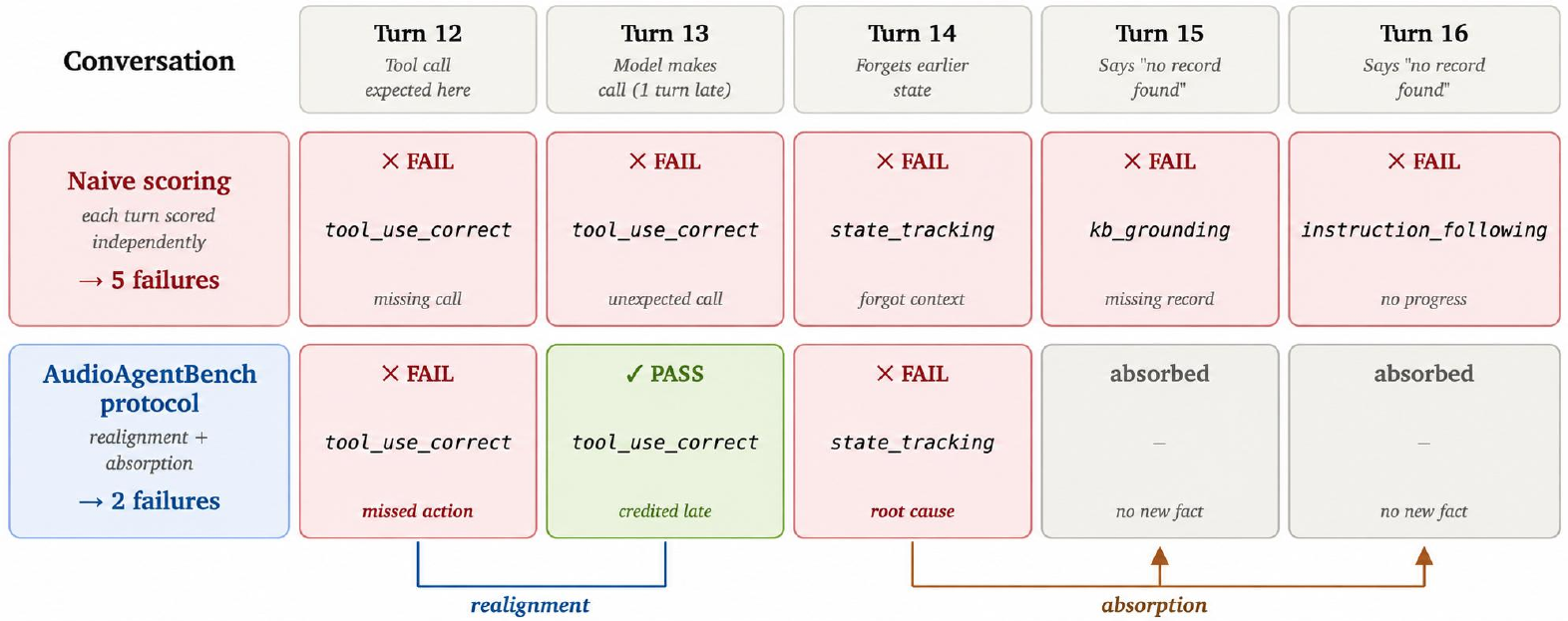}
\caption{Realignment credits Turn 13's late call and preserves Turn 12's missed action. The state error at Turn 14 absorbs the later accurate ``no record found'' replies, but does not absorb fabricated facts. The protocol counts two failures instead of five.}
\label{fig:protocol}
\end{figure}

The judge runs in two phases. The first phase scores each turn locally against the golden expectation. The second phase reviews the full conversation, applies realignment, and applies conditional absorption. Full per-turn reasoning is required at both phases, which makes the scoring inspectable. Figure~\ref{fig:protocol} shows a representative example.

\subsection{LLM Judge and Audit}
\label{sec:judge}

The default judge is Claude Opus 4.5~\citep{claude45}. A secondary judge backend uses Gemini 3.1 Pro~\citep{gemini31} for audit runs. The judge receives the model's transcript, the golden expectation, the full knowledge base, the turn-taking analysis, and the scoring dimensions for each turn, and produces structured JSON with per-turn scores and reasoning. We compute agreement between judges on a stratified subset of 17 dual-judged rehydrated runs spanning all six benchmarks; agreement on tool use and instruction following is substantial to near perfect ($\kappa = 0.88$ and $0.82$). Full results are in Appendix~\ref{app:judge}. An expanded audit covers 30{,}107 dimension-level decisions on the text/ASR runs, with 89.1\% tool use agreement ($\kappa=0.78$). A 100-turn human pilot yields 79.3\% tool use agreement and 80.5\% agreement on whether any dimension fails; Appendices~\ref{app:extendedjudge}--\ref{app:human} give the full automated audit and preliminary human results.

\section{Experiments and Results}
\label{sec:experiments}

\subsection{Setup}

We evaluate seven realtime voice agent systems: GPT Realtime, Gemini 2.5 Flash Live, Gemini 3.1 Flash Live, Grok Realtime, Ultravox v0.7, Nova Sonic 2, and GLM Realtime Flash. The finalized run set contains 420 continuous-session runs: 7 models, 6 benchmarks, 10 runs per model-benchmark pair, split as 5 TTS and 5 human-recorded runs per pair. All 420 runs have run-level summaries. Per-turn diagnostic traces cover 14{,}907 judged turns from 408 of the 420 runs; the remaining 12 runs produced no scoreable turns. We separate all-run analyses from complete-turn diagnostic analyses to avoid mixing denominators. All-run analyses (overall leaderboard, task-level rankings, per-benchmark TTS-vs-human shifts, run-to-run consistency) use the full 420 runs. Complete-turn diagnostic analyses (action-bearing tool use accuracy, dimension breakdowns, half-half degradation, per-dimension audio shift, cascade lift, naive-vs-protocol ablation) use the 408-run subset. Per-model deployment details are in Appendix~\ref{app:models}.

\subsection{Top Overall Scores Are Close; Domain Wins Reorder}
\label{sec:results-tied}

\begin{figure}[t]
\centering
\includegraphics[width=\linewidth]{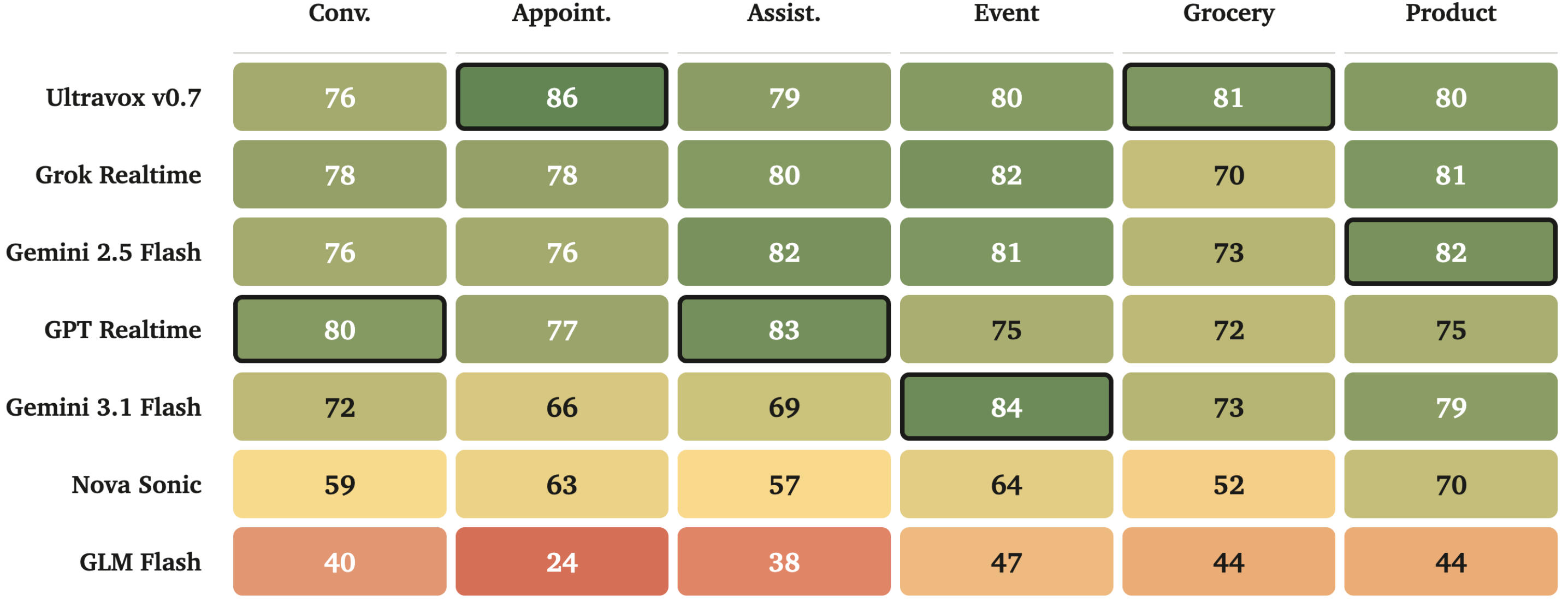}
\caption{Pass rates (\%) by system and benchmark across all 420 runs. Outlines mark task winners; no system wins more than two of the six tasks.}
\label{fig:heatmap}
\end{figure}

Table~\ref{tab:leaderboard} reports run-level overall and per-dimension diagnostic pass rates. The top four models are within 3.2 percentage points of each other on overall pass rate, and their 95\% confidence intervals overlap substantially, so any ranking among Ultravox, Gemini 2.5, Grok, and GPT under aggregate scoring is fragile. On the breakdown by task (Figure~\ref{fig:heatmap}), no model wins more than two of the six benchmarks: Ultravox wins AppointmentBench and GroceryBench, GPT wins ConversationBench and AssistantBench, Gemini 2.5 wins ProductBench, and Gemini 3.1 wins EventBench. Domain coverage is therefore not cosmetic; rankings by task reorder substantially across benchmarks, which is precisely what a multi-domain benchmark is designed to reveal.

\begin{table}[t]
\centering
\footnotesize
\caption{Run-level overall scores and per-dimension pass rates. Overall reports the mean $\pm$ 95\% CI over 60 runs per system (420 total). Other columns use the 408-run diagnostic subset. Core overall pools applicable judgments of tool use, instruction following, and KB grounding.}
\label{tab:leaderboard}
\begin{tabular}{lrrrrrrr}
\toprule
Model & All-run overall & Core overall & Tool use & Instr. & KB & State & Ambig. \\
\midrule
Ultravox v0.7      & $80.3\pm2.3$ & 82.1 & 60.2 & 86.4 & 86.9 & 75.7 & 80.7 \\
Gemini 2.5 Flash   & $78.2\pm2.1$ & 79.6 & 56.2 & 82.0 & 86.7 & 63.7 & 75.7 \\
Grok Realtime      & $78.1\pm2.4$ & 80.9 & 47.9 & 87.9 & 87.6 & 68.9 & 74.9 \\
GPT Realtime       & $77.1\pm2.6$ & 79.4 & 61.4 & 81.7 & 84.7 & 68.4 & 71.0 \\
Gemini 3.1 Flash   & $73.9\pm3.3$ & 75.3 & 55.8 & 76.5 & 82.5 & 61.3 & 70.3 \\
Nova Sonic 2         & $60.8\pm2.8$ & 63.9 & 44.1 & 60.0 & 75.9 & 39.8 & 61.6 \\
GLM Realtime Flash & $39.4\pm2.7$ & 38.7 & 19.3 & 32.9 & 53.4 & 16.6 & 39.8 \\
\bottomrule
\end{tabular}
\end{table}

\subsection{Action-Bearing Tool Use Is the Bottleneck}
\label{sec:results-tool}

On the 408-run complete-turn subset, action-bearing tool use accuracy is the lowest core dimension for every model. The strongest model on this metric (GPT Realtime) reaches 61.4\%, and the gap to the next weakest core dimension is at least 13.6 percentage points across the seven models in Table~\ref{tab:leaderboard}. Models are consistently better at producing the right \emph{words} than at producing the right \emph{actions}.

The action gap widens further by domain. AppointmentBench, despite being only 25 turns, drives mean action-bearing tool use accuracy across models down to 32.3\%. The task repeatedly forces the agent to distinguish Daniel from Danielle Nolan and Perry from Barry while the user edits and reverses a phone number; even strong models confuse the entities or call the wrong patient record. The pattern supports a sharper claim than ``longer conversations are harder.'' Confusable entities combined with state-changing actions stress current voice agents more than length alone. Per-benchmark action-bearing tool use ranges from 32.3\% on AppointmentBench to 64.0\% on ConversationBench (Appendix~\ref{app:benchtool}).

\subsection{Task Complexity Matters Beyond Conversation Length}
\label{sec:results-degradation}

To test whether longer conversations are harder, we measure how each dimension changes between the first and last halves of each benchmark (Table~\ref{tab:degradation}). Length alone does not predict degradation. ConversationBench (75 turns) loses 11.5 percentage points on tool use between halves and gains 6.4 on state tracking. GroceryBench (30 turns) loses 40.5 on tool use and 40.4 on state tracking. The benchmark with less than half the length shows about 3.5 times the tool use decline.

\begin{table}[t]
\centering
\footnotesize
\caption{Performance change (percentage points) between the first and last halves of each benchmark, averaged across models on the 408-run complete-turn subset. GroceryBench is the steepest in degradation despite being among the shortest tasks.}
\label{tab:degradation}
\begin{tabular}{lrrrr}
\toprule
Benchmark (turns) & Tool use & Instr. & KB & State \\
\midrule
GroceryBench (30)      & $-40.5$ & $-33.1$ & $-22.2$ & $-40.4$ \\
EventBench (29)        & $-15.9$ & $-19.5$ & $-20.7$ & $-25.9$ \\
ConversationBench (75) & $-11.5$ & $-19.3$ & $-0.8$  & $+6.4$  \\
AssistantBench (31)    & $+4.2$  & $-21.1$ & $-13.5$ & $-16.9$ \\
AppointmentBench (25)  & $-12.3$ & $-11.9$ & $-4.9$  & $-12.7$ \\
ProductBench (31)      & $-3.7$  & $-10.8$ & $-3.8$  & $-10.4$ \\
\bottomrule
\end{tabular}
\end{table}

The gap is consistent with differences in state topology. GroceryBench modifies the same cart across almost every turn. A wrong item, quantity, or substitution can corrupt the next request and the final reconciliation. ConversationBench is much longer, but most of its turns are independent questions against a static schedule, with bursts of state-dependent activity rather than continuous state evolution. KB grounding, which depends on the static system prompt rather than accumulated state, holds up across length, while tool use and state tracking, which depend on conversation state, do not.

\subsection{Errors Cascade in Stateful Tasks}
\label{sec:results-cascade}

A failure at turn $N$ is associated with a higher probability of failure at turn $N{+}1$. Across the 408-run subset, the cascade lift is $1.97{\times}$. The next turn fails 67.2\% of the time after a failed turn, compared to 34.1\% after a passed turn. The lift varies sharply by benchmark (Table~\ref{tab:cascade}). On GroceryBench, the lift is $3.15{\times}$, and once cart state is corrupted, recovery is rare. On ProductBench, where comparison shopping queries are more independent, the lift is only $1.41{\times}$.

\begin{table}[t]
\centering
\footnotesize
\caption{Cascade lift by benchmark on the 408-run complete-turn subset. Lift is $P(\text{fail}_{N+1} \mid \text{fail}_{N}) / P(\text{fail}_{N+1} \mid \text{pass}_{N})$.}
\label{tab:cascade}
\begin{tabular}{lrrr}
\toprule
Benchmark & After pass (\%) & After fail (\%) & Cascade lift \\
\midrule
GroceryBench      & 25.4 & 79.9 & $\mathbf{3.15\times}$ \\
AppointmentBench  & 32.5 & 77.2 & $2.37\times$ \\
EventBench        & 32.5 & 66.5 & $2.05\times$ \\
ConversationBench & 33.8 & 65.0 & $1.92\times$ \\
AssistantBench    & 41.0 & 63.7 & $1.55\times$ \\
ProductBench      & 38.2 & 54.0 & $1.41\times$ \\
\bottomrule
\end{tabular}
\end{table}

The cascade pattern explains why conditional absorption matters. Without absorption, every downstream consequence of a missed action can inflate the apparent failure count. With absorption, the original missed action still fails, but later turns can pass when the model accurately reports that the missing record does not exist. If the model invents a fact about the missing record, the later turn remains a failure. This rule lets the protocol separate recovery from hallucination.

\subsection{Audio Modality Shifts the Failure Profile}
\label{sec:results-audio}

\begin{figure}[t]
\centering
\begin{subfigure}[b]{0.46\textwidth}
\centering
\includegraphics[width=\linewidth]{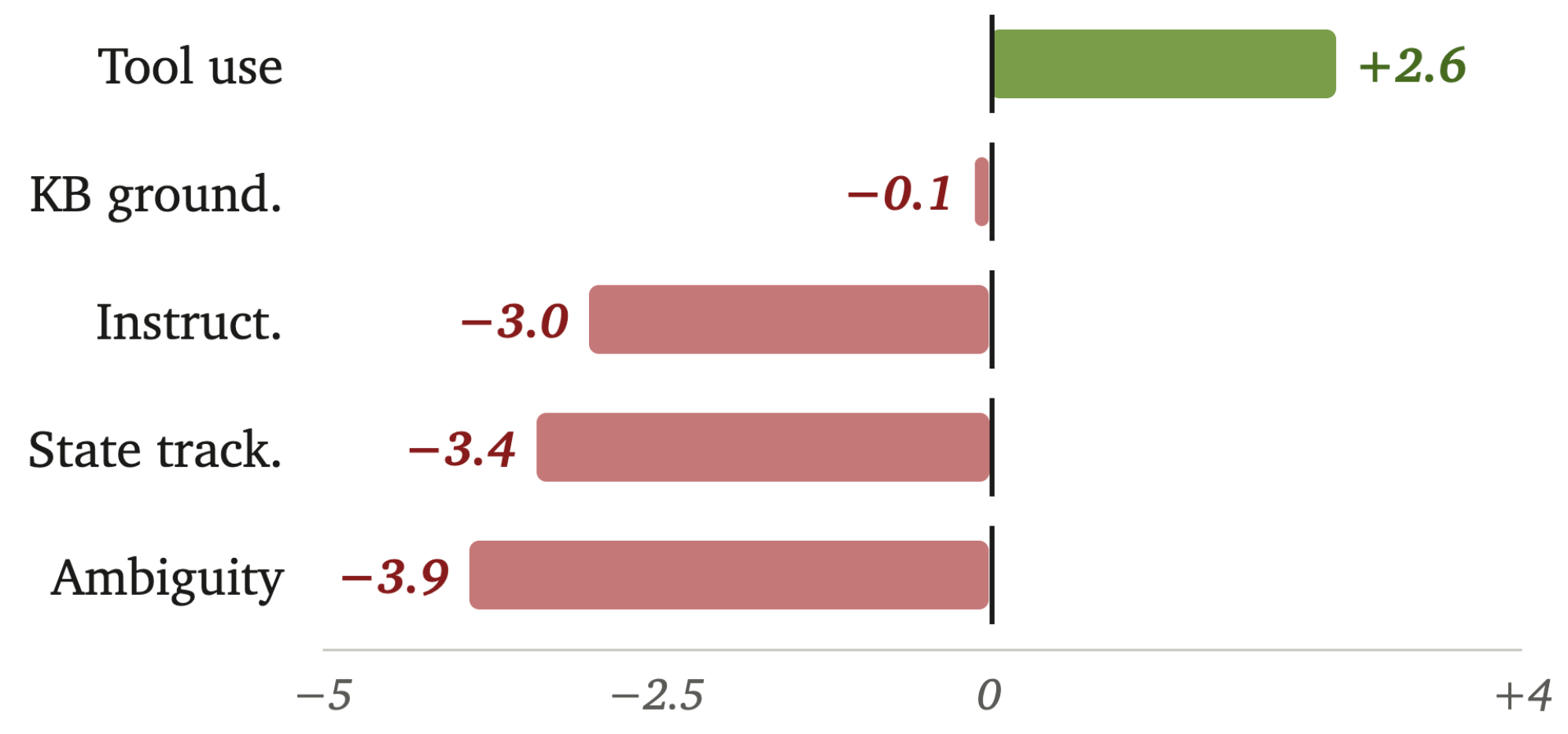}
\caption{Per-dimension shift, 408-run subset.}
\label{fig:audio-dim}
\end{subfigure}
\hfill
\begin{subfigure}[b]{0.50\textwidth}
\centering
\includegraphics[width=\linewidth]{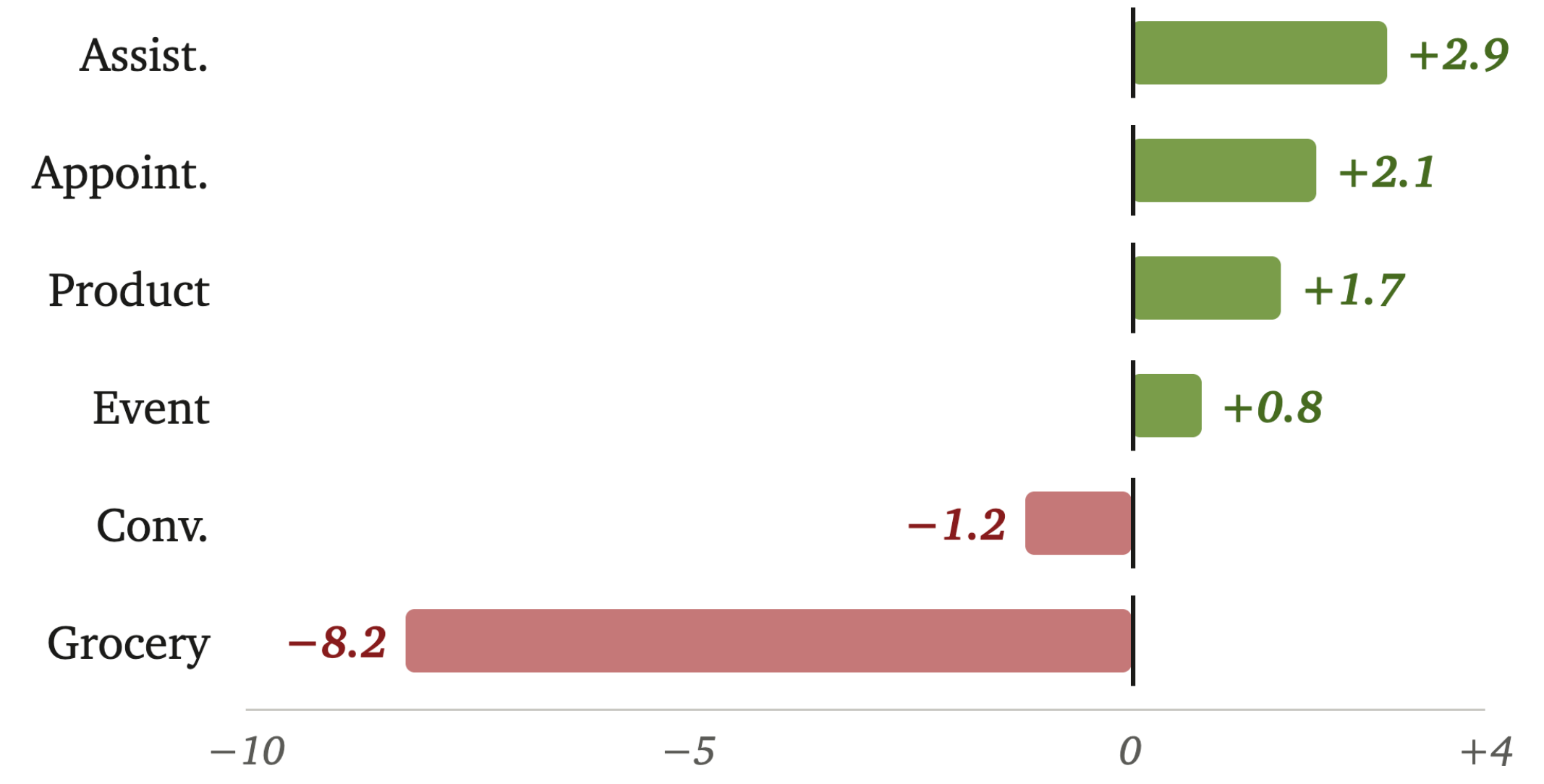}
\caption{Per-benchmark overall shift, all 420 runs.}
\label{fig:audio-bench}
\end{subfigure}
\caption{Shift from TTS to human-recorded audio (percentage points). Ambiguity handling, state tracking, and instruction following decline; tool use improves, while KB grounding changes little. The effect varies by domain.}
\label{fig:audio}
\end{figure}

Switching from TTS to human-recorded audio changes which dimensions break, with little change in aggregate pass rate. Shifts vary by benchmark (Figure~\ref{fig:audio}b): GroceryBench drops 8.2 points on human audio, plausibly because phonetic confusions such as \emph{flower}/\emph{flour} and \emph{fifteen}/\emph{fifty} are harder to disambiguate from natural speech than synthetic prosody, while AppointmentBench (+2.1) and AssistantBench (+2.9) gain, plausibly because human speakers articulate confusable names and numerals more distinctly than monotone TTS. The small aggregate change obscures differences across benchmarks.

In Figure~\ref{fig:audio}a, action-bearing tool use improves on human-recorded audio, while ambiguity handling and instruction following decline. KB grounding changes little. The tracks differ in speaker, prosody, device, and environment, so the comparison does not isolate any one acoustic factor.

\subsection{Ablation: Naive vs.\ Protocol Scoring}
\label{sec:results-ablation}

\begin{figure}[t]
\centering
\includegraphics[width=\linewidth]{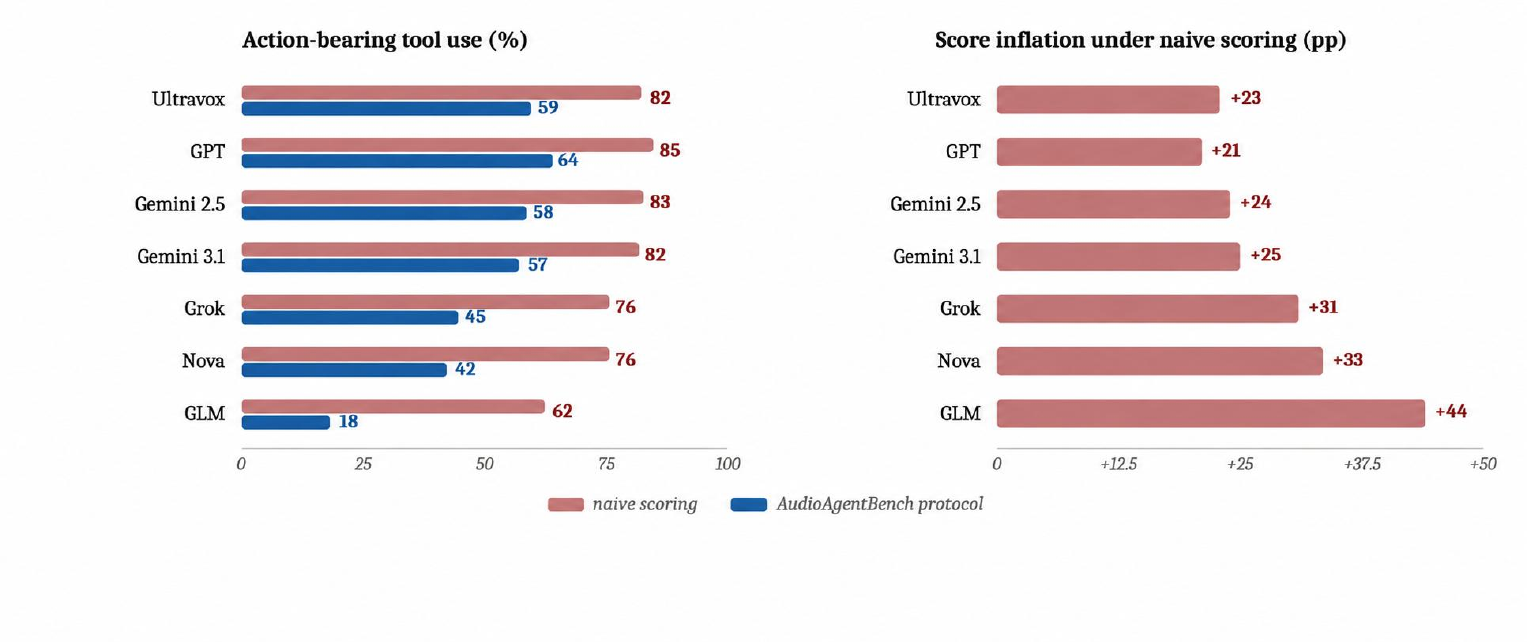}
\vspace{-35pt}
\caption{Effect of dimension scoping on tool use pass rates for the same 408-run traces. Counting no-action turns as passes inflates scores by 22--44 percentage points and compresses the gap between systems. Labels are rounded independently.}
\label{fig:ablation}
\end{figure}

We test the effect of dimension scoping by re-aggregating the same 408-run traces under a naive policy that treats no-action turns as tool use passes (no category gating on tool use) and applies extended dimensions to every turn (no gating of state tracking or ambiguity). Figure~\ref{fig:ablation} reports the comparison. Apparent tool use accuracy inflates by 22--44 percentage points across models. The inflation is uneven: stronger models gain less (Ultravox $+23.1$, GPT $+22.4$) than weaker models (Nova $+33.4$, GLM $+44.0$). Naive scoring therefore not only inflates absolute scores; it compresses the visible gap between strong and weak systems on the dimension that matters most for deployment. 

The ablation isolates the effect of dimension scoping on the same traces; it does not separately test realignment or absorption. The same judge labels both policies, so the comparison holds the judge labels fixed and isolates the aggregation policy.

\subsection{Text and Open-Weight Baselines}
\label{sec:baselines}

We evaluate GPT-4o, Gemini 2.5 Flash, and Qwen2.5-72B-Instruct~\citep{qwen25} on original text or Whisper large-v3-turbo~\citep{whisper_turbo} transcripts of TTS or human audio. All conditions share tasks, tools, the continuous-session protocol, and judge, with five repeats per benchmark (30 runs per model and input condition; 270 total). Table~\ref{tab:baselines} summarizes the results; Appendix~\ref{app:baselines} gives all dimension scores and intervals.

\begin{table}[t]
\centering
\footnotesize
\setlength{\tabcolsep}{5pt}
\caption{Text/ASR baseline pass rates (\%). Overall reports the mean and 95\% CI over 30 runs per model and input condition; tool use includes applicable judgments.}
\label{tab:baselines}
\begin{tabular}{@{}lrrrrrr@{}}
\toprule
 & \multicolumn{2}{c}{Original text} & \multicolumn{2}{c}{Whisper (TTS)} & \multicolumn{2}{c}{Whisper (human)} \\
\cmidrule(lr){2-3}\cmidrule(lr){4-5}\cmidrule(l){6-7}
System & Overall & Tool & Overall & Tool & Overall & Tool \\
\midrule
GPT-4o & $76.2\pm6.5$ & 59.1 & $74.4\pm4.8$ & 55.9 & $69.4\pm4.1$ & 49.7 \\
Gemini 2.5 Flash & $71.6\pm6.6$ & 51.2 & $73.1\pm6.5$ & 54.6 & $74.5\pm3.9$ & 55.6 \\
Qwen2.5-72B & $60.5\pm9.5$ & 19.4 & $64.0\pm10.3$ & 28.0 & $57.3\pm6.2$ & 23.5 \\
\bottomrule
\end{tabular}
\end{table}

Tool use is the lowest dimension for each model on original text, so ASR errors cannot fully explain the action bottleneck. ASR effects vary across models. Original text removes transcription noise but is not a universal ceiling; text and realtime endpoints differ in training, decoding, and session handling.

The local Step-Audio-2-mini baseline~\citep{stepaudio2} adds 60 audio runs, with $37.4\pm3.7$ overall and 14.7\% tool use. Step often describes actions without tool events. A tool-choice smoke test produced a function call, but prompt and schema settings may affect transfer. Appendix~\ref{app:stepaudio} reports the task breakdown.

\section{Discussion} \label{sec:discussion}

The evaluation supports four claims relevant to deployment. First, voice agents can sound correct while failing to act. Tool use trails instruction following and grounding for every evaluated model, and a confusable-name task drives action-bearing tool use to 32.3\%. Second, the results suggest that state structure matters more than turn count. Production stress tests should therefore target the specific state dependencies present in the deployment domain rather than simply lengthening conversations. Third, recovery should be a primary metric. After a failure in GroceryBench, the next turn fails $3.15{\times}$ as often as after a pass, so robust agents need explicit repair behavior after missed or wrong actions, not just high initial accuracy. Finally, the TTS and human-recorded tracks revealed different failure patterns across tasks. Evaluating both tracks helps show where performance is sensitive to the choice of recordings.

The protocol contribution has a methodological implication beyond AudioAgentBench. Per-turn scoring is attractive because it localizes failures, but per-turn scoring creates artifacts in sequential tasks. A correct late call should not fail twice. A missing upstream action should not create many independent downstream state failures. At the same time, hallucinated downstream answers must remain visible. AudioAgentBench's protocol encodes these distinctions, and the dimension scoping ablation shows one effect on aggregate scores. Counting no-action turns as passes inflates apparent action accuracy by 22--44 points and compresses leaderboard gaps by more than 20. The open evaluation tool supports tests of voice agent robustness before deployment.

\paragraph{Limitations.} AudioAgentBench is English-only with a limited speaker distribution that does not represent the full range of accents, background noise, or speech impairments that real deployments face, so improvements measured here may not generalize to all user populations. Fixed traces enable reproducibility and per-turn diagnosis but do not capture open-ended user adaptation, barge-in, or adaptive adversarial behavior. Twelve of the 420 runs produced no scoreable turns; we separate all-run and complete-turn analyses to avoid mixing denominators. The automated audits and preliminary human pilot show stronger agreement on tool use than on open-ended dimensions; the small human sample limits conclusions about the latter. Closed APIs prevent component-level failure attribution, and same-provider text endpoints are not matched modality controls. Finally, model APIs evolve quickly; the numbers here represent evaluated versions and should be treated as a snapshot.

\section{Conclusion}
\label{sec:conclusion}

We introduced AudioAgentBench, a fixed-trace benchmark suite for multi-turn voice agents with tools, knowledge bases, golden expectations, and matched TTS and human-recorded audio. We paired the suite with a diagnostic scoring protocol that combines category-aware dimension scoring, cross-turn tool call realignment, and conditional penalty absorption. Across 420 finalized runs and a 408-run complete-turn subset, current realtime voice agent systems show a consistent action bottleneck on tool use, close overall scores at the top of an aggregate leaderboard with strong domain-level reordering, error cascades up to $3.15{\times}$ in stateful tasks, greater degradation on some shorter, stateful tasks, and a domain-specific shift in failure profile from TTS to human audio. The naive-vs-protocol ablation shows that the effect of dimension scoping is large enough to change comparisons relevant to deployment. These findings argue for voice agent evaluations that preserve reproducibility while exposing where in a long conversation a model actually breaks.

\clearpage
\section*{Acknowledgments}
We thank Minhajul Hoque for improvements to the LLM judge and rehydration pipeline, refinements to per-turn benchmark contracts and golden responses across our suite, and valuable feedback during early ideation and on evaluation methodology.
We thank Kwindla Hultman Kramer for the open-source release of \href{https://github.com/kwindla/aiewf-eval}{\texttt{aiewf-eval}} and Pipecat. ConversationBench builds on his original 30-turn AI Engineer World's Fair conference assistant benchmark, and our realtime pipeline is built on top of Pipecat.

\bibliographystyle{plain}
\bibliography{ref}

\newpage
\appendix

\section{Turn schema example}
\label{app:schema}

An abridged example from ConversationBench:

{\small
\begin{verbatim}
{
  "turn_id": 34,
  "input_text": "Find Dr. Kumar's talk. If it's in the morning, register me.",
  "golden_text": "Found it -- 10:30 AM on June 4th. I've registered you.",
  "required_function_call": [
    {"name": "register_for_session",
     "args": {"name": "Jennifer Smith", "session_id": "925301"}}
  ],
  "function_call_response": [
    {"status": "success",
     "message": "Registered Jennifer Smith for 925301"}
  ],
  "categories": ["multi_step_tool", "long_range_memory"],
  "scoring_dimensions": [
    "tool_use_correct", "instruction_following",
    "kb_grounding", "state_tracking"
  ]
}
\end{verbatim}
}

The \texttt{categories} field gates which extended dimensions are scored on this turn (state tracking is in scope because of \emph{long\_range\_memory}); the \texttt{scoring\_dimensions} field is the resulting evaluation rubric.

\section{Model Configurations}
\label{app:models}

\begin{table}[htbp]
\centering
\small
\setlength{\tabcolsep}{4pt}
\renewcommand{\arraystretch}{1.15}
\caption{Documented system properties and integration scope. For closed APIs, provider documentation describes the interface or model family; we cannot independently verify the deployed internal pipeline. Open weights make the released checkpoint inspectable, without exposing every detail of a hosted service.}
\label{tab:models}
\begin{tabularx}{\linewidth}{@{}>{\RaggedRight\arraybackslash}p{0.24\linewidth}>{\RaggedRight\arraybackslash}X>{\RaggedRight\arraybackslash}p{0.24\linewidth}@{}}
\toprule
System / provider & Documented properties & Evaluated integration \\
\midrule
GPT Realtime / OpenAI~\citep{openai_realtime} & Provider describes a model that directly processes and generates audio. Closed API; internal composition is unverified. & WebSocket realtime audio and tool events. \\
Gemini 2.5 Flash Live / Google~\citep{gemini25_flash_live} & Native-audio Live model. Closed API; internal composition is unverified. & Bidirectional streaming with reconnection hooks. \\
Gemini 3.1 Flash Live / Google~\citep{gemini31_flash_live} & Audio-to-audio Live model with text and audio output. Closed API; internal composition is unverified. & Gemini 3.1 Flash Live preview. \\
Grok Realtime / xAI~\citep{xai_voice_agent} & Service with speech input, speech output, and tool calls. Closed API; internal composition is unverified. & OpenAI-compatible realtime protocol. \\
Nova Sonic 2 / AWS~\citep{nova_sonic} & Provider documents a speech-to-speech model. Closed Bedrock service; internal composition is unverified. & Streaming sessions with rotation. \\
GLM Realtime Flash / Zhipu AI~\citep{glm_realtime} & Streaming speech, text output, and tool events. The hosted pipeline is not established by documentation of other GLM-Voice models. & 16\,kHz audio and session rotation. \\
Ultravox v0.7 / Fixie AI~\citep{ultravox_v07} & Open weights; audio representations enter the language model without a separate ASR transcript. The model emits text; the service supplies speech output. & REST-initiated WebSocket service. \\
Step-Audio-2-mini / StepFun~\citep{stepaudio2} & Open weights with audio input and audio generation. The added evaluation uses the released checkpoint locally. & Same task schemas, audio tracks, mock results, and judge. \\
\bottomrule
\end{tabularx}
\end{table}

The first seven entries form the original 420-run cohort. Step-Audio-2-mini adds 60 runs, reported separately in Appendix~\ref{app:stepaudio}. The transcript conditions use GPT-4o, Gemini 2.5 Flash, or Qwen2.5-72B-Instruct, with Whisper large-v3-turbo for the ASR conditions. No provider exposes an exact text-only counterpart to every evaluated realtime endpoint, so same-provider comparisons do not isolate a modality effect.

\section{Per-Benchmark Action-Bearing Tool Use}
\label{app:benchtool}

Mean action-bearing tool use accuracy on the 408-run complete-turn subset, across models:

\begin{table}[h]
\centering
\small
\begin{tabular}{lr}
\toprule
Benchmark & Action-bearing tool use \\
\midrule
AppointmentBench  & 32.3\% \\
ProductBench      & 39.0\% \\
AssistantBench    & 44.7\% \\
EventBench        & 50.1\% \\
GroceryBench      & 51.7\% \\
ConversationBench & 64.0\% \\
\bottomrule
\end{tabular}
\end{table}

\section{Inter-Judge Audit}
\label{app:judge}

We compute Claude Opus 4.5 vs.\ Gemini 3.1 Pro agreement on a stratified subset of 17 dual-judged rehydrated runs spanning all six benchmarks and five models; rehydrated runs are used because each turn is evaluated with golden prior context, removing ambiguity introduced by cascading errors in full sequential runs. We report Cohen's $\kappa$, mean signed difference (Claude $-$ Gemini), and mean absolute difference per dimension.

\begin{table}[h]
\centering
\small
\caption{Dual-judge agreement on a stratified subset of 17 rehydrated runs (Claude Opus 4.5 vs.\ Gemini 3.1 Pro).}
\label{tab:judge}
\begin{tabular}{lrrrr}
\toprule
Dimension & $\kappa$ & Mean signed $\Delta$ (pp) & Mean $|\Delta|$ (pp) & Runs with $|\Delta|>10$pp \\
\midrule
\texttt{tool\_use\_correct}      & 0.881 & $+5.2$ & 5.4 & 2 / 17 \\
\texttt{instruction\_following}  & 0.822 & $+2.2$ & 4.4 & 3 / 17 \\
\texttt{kb\_grounding}           & 0.467 & $-3.3$ & 3.9 & 2 / 17 \\
\bottomrule
\end{tabular}
\end{table}

Judgments of tool use and instruction following are highly reproducible across judges ($\kappa = 0.88$ and $0.82$). The signed delta is near zero on instruction following ($+2.2$\,pp) and small on tool use ($+5.2$\,pp), with Claude slightly more lenient on average. KB grounding shows moderate agreement ($\kappa = 0.47$), partly attributable to ceiling effects: with base pass rates of 91\% (Claude) and 94\% (Gemini), small systematic differences disproportionately suppress $\kappa$ even when absolute score differences are modest (mean $|\Delta| = 3.9$\,pp). The headline action results in the main paper are anchored to tool use; we treat absolute instruction and grounding rates as dependent on the judge.

\section{Run-to-Run Consistency}
\label{app:consistency}

The coefficient of variation (CV) of per-run pass rates summarizes variability across tasks and audio modes. For each model we compute CV$=\sigma/\mu$ over its 60 continuous-session runs (all 420 finalized runs, 10 per model-benchmark pair), where $\mu$ is the mean run-level pass rate and $\sigma$ is the sample standard deviation. Pearson correlation between mean pass rate and CV across the seven models is $r=-0.96$ ($p=0.001$), so stronger models are also more consistent. Gemini 2.5 Flash has the lowest CV (0.11); GLM Realtime Flash has the highest (0.27). No model in our evaluation has both high mean accuracy and high run-to-run variance.

\section{Rehydrated vs. Continuous Sessions}
\label{app:rehydration}

Continuous-session runs let failures compound: a missed tool call at turn $N$ can corrupt the conversation state that turn $N+1$ depends on. The cascade analysis in Section~\ref{sec:results-cascade} quantifies how often this happens, but it does not separate ``the model was bad at this turn in isolation'' from ``the model was bad at this turn because earlier turns corrupted its state.''

Rehydrated runs test sensitivity to prior context. Before each scored turn, the conversation history is reset to the golden prior context: the model receives the user's input as if every previous turn had been answered correctly. The per-turn score is therefore a measure of local difficulty, with no accumulated drift. A positive rehydrated-minus-continuous gap indicates sensitivity to prior context; a small gap indicates little change under this context reset.

We run this comparison across all six benchmarks and five realtime voice agent systems (30 runs, 1{,}105 judged turns). Table~\ref{tab:rehydration} reports aggregate pass rates for tool use and state tracking.

\begin{table}[h]
\centering
\small
\caption{Rehydrated pass rates per benchmark, averaged across five realtime voice agent systems (audio models only, Claude judge).}
\label{tab:rehydration}
\begin{tabular}{lrrrr}
\toprule
Benchmark (turns) & Tool use & Instruction & KB & State \\
\midrule
GroceryBench (30)      & 85.2\% & 72.0\% & 86.7\% & 84.6\% \\
AppointmentBench (25)  & 75.6\% & 83.2\% & 91.2\% & 88.4\% \\
EventBench (29)        & 75.0\% & 84.1\% & 92.4\% & 95.3\% \\
ProductBench (31)      & 67.6\% & 82.6\% & 92.9\% & 87.1\% \\
AssistantBench (31)    & 66.2\% & 72.3\% & 86.5\% & 76.7\% \\
ConversationBench (75) & 65.6\% & 80.8\% & 86.9\% & 80.0\% \\
\bottomrule
\end{tabular}
\end{table}

The rehydrated gap concentrates on the benchmarks with the highest cascade lift. GroceryBench (cascade lift $3.15\times$, Table~\ref{tab:cascade}) and AppointmentBench ($2.37\times$) see the largest tool use improvements (+24.6\,pp and +41.9\,pp), while ConversationBench ($1.92\times$) shows almost no tool use gain ($-$4.7\,pp) and a moderate state tracking gain (+19.7\,pp). These are the five-system comparison deltas, not differences from the seven-system averages in Appendix~\ref{app:benchtool}. The pattern is consistent with sensitivity to accumulated history.

\section{Per-Model Cascade Recovery}
\label{app:cascade-models}

Table~\ref{tab:cascade-models} reports cascade lift by model. Among the strong models, GPT Realtime has the highest cascade ratio ($2.14\times$), recovering less reliably from its own failures than Ultravox or the Gemini family despite competitive overall accuracy. GLM Realtime Flash shows the lowest lift ($1.20\times$), but this does not reflect good recovery: its baseline failure rate after a pass (73.6\%) is already high enough that a prior failure provides little additional signal.

\begin{table}[h]
\caption{Per-model cascade lift on the 408-run complete-turn subset. Lift is $P(\mathrm{fail}_{N+1} \mid \mathrm{fail}_N) / P(\mathrm{fail}_{N+1} \mid \mathrm{pass}_N)$.}
\label{tab:cascade-models}
\centering
\small
\begin{tabular}{@{}lccc@{}}
\toprule
Model & After pass (\%) & After fail (\%) & Cascade lift \\
\midrule
GPT Realtime       & 27.8 & 59.4 & $\mathbf{2.14\times}$ \\
Ultravox v0.7      & 29.0 & 52.0 & $1.79\times$ \\
Gemini 3.1 Flash   & 31.5 & 55.9 & $1.77\times$ \\
Gemini 2.5 Flash   & 32.6 & 57.6 & $1.77\times$ \\
Grok Realtime      & 32.3 & 55.9 & $1.73\times$ \\
Nova Sonic 2         & 45.2 & 74.6 & $1.65\times$ \\
GLM Realtime Flash & 73.6 & 87.9 & $1.20\times$ \\
\bottomrule
\end{tabular}
\end{table}

\section{Hallucinated Tool Calls}
\label{app:hallucination}

We detect tool call hallucinations by identifying turns where the judge reasoning flags fabrication, or where the model claims an action was performed but no tool call was made. Hallucination rates vary substantially by model, ranging from 4.4\% (Ultravox v0.7) to 14.5\% (GLM Realtime Flash). GLM Realtime Flash hallucinates tool actions at roughly three times the rate of the strongest models.

\section{Latency}
\label{app:latency}

We measure server time to first byte (TTFB) from event logs. Median TTFB ranges from 90\,ms (Gemini 3.1 Flash Live) to 1{,}972\,ms (GLM Realtime Flash), a difference of an order of magnitude. Voice-to-voice latency, measured from the end of user speech to the beginning of model speech via Silero VAD~\citep{silero}, captures user-perceived delay including server-side VAD and silence padding that server-reported TTFB metrics miss.

\FloatBarrier
\input{rr_additions.tex}

\clearpage

\end{document}

%% file: rr_additions.tex
\section{Text and ASR Baselines}
\label{app:baselines}

We evaluate GPT-4o, Gemini 2.5 Flash, and Qwen2.5-72B-Instruct under three text input conditions. The gold condition uses the original user text. The other conditions use Whisper large-v3-turbo transcripts of the TTS or human-recorded audio. Each model receives the same task instructions, tools, and knowledge base under the continuous-session protocol, and Claude Opus 4.5 scores every condition. Five repeats on each of the six benchmarks give 30 runs per row and 270 runs across the nine conditions.

\begin{table}[htbp]
\centering
\footnotesize
\setlength{\tabcolsep}{3.5pt}
\caption{Text and ASR baseline pass rates (\%) with 95\% confidence interval half-widths. Each row contains 30 runs. Overall is the mean run-level pass rate across the applicable dimensions; the other columns report dimension-level scores.}
\label{tab:baselineintervals}
\begin{tabular}{@{}lrrrrrr@{}}
\toprule
Input & Overall & Tool use & Instr. & KB & Ambig. & State \\
\midrule
\multicolumn{7}{@{}l}{\textbf{GPT-4o}} \\
Gold text & $76.2\pm6.5$ & $59.1\pm12.0$ & $76.9\pm9.0$ & $87.7\pm4.0$ & $76.0\pm9.5$ & $68.5\pm8.2$ \\
ASR (TTS) & $74.4\pm4.8$ & $55.9\pm9.4$ & $76.4\pm6.4$ & $83.9\pm4.5$ & $56.2\pm12.0$ & $73.3\pm7.8$ \\
ASR (human) & $69.4\pm4.1$ & $49.7\pm8.1$ & $72.1\pm5.8$ & $82.4\pm3.0$ & $55.8\pm8.1$ & $58.8\pm6.1$ \\
\addlinespace[3pt]
\multicolumn{7}{@{}l}{\textbf{Gemini 2.5 Flash}} \\
Gold text & $71.6\pm6.6$ & $51.2\pm10.8$ & $68.9\pm9.2$ & $88.1\pm6.1$ & $72.0\pm10.9$ & $58.4\pm11.7$ \\
ASR (TTS) & $73.1\pm6.5$ & $54.6\pm10.2$ & $74.6\pm7.6$ & $87.3\pm5.7$ & $78.0\pm8.1$ & $56.0\pm11.5$ \\
ASR (human) & $74.5\pm3.9$ & $55.6\pm6.6$ & $75.5\pm5.4$ & $88.5\pm2.8$ & $75.5\pm6.8$ & $58.5\pm7.3$ \\
\addlinespace[3pt]
\multicolumn{7}{@{}l}{\textbf{Qwen2.5-72B-Instruct}} \\
Gold text & $60.5\pm9.5$ & $19.4\pm8.7$ & $59.7\pm11.2$ & $77.3\pm7.5$ & $54.3\pm11.3$ & $48.2\pm12.9$ \\
ASR (TTS) & $64.0\pm10.3$ & $28.0\pm10.3$ & $66.4\pm11.1$ & $76.1\pm10.3$ & $65.8\pm12.8$ & $49.8\pm13.8$ \\
ASR (human) & $57.3\pm6.2$ & $23.5\pm6.0$ & $60.0\pm6.6$ & $73.0\pm5.8$ & $52.9\pm8.3$ & $44.4\pm7.4$ \\
\bottomrule
\end{tabular}
\end{table}

Gold text removes transcription error for the chosen text model but does not define a universal performance ceiling. The gold-to-ASR (TTS) differences in overall score are $-1.8$, $+1.5$, and $+3.5$ percentage points for GPT-4o, Gemini, and Qwen. The ASR (human) minus ASR (TTS) differences are $-5.0$, $+1.4$, and $-6.7$ points. These aggregate differences do not imply a uniform transcription penalty. Nor do comparisons with the same provider's realtime endpoint isolate audio modality: the text and realtime endpoints differ in model, training, decoding, and session behavior.

\section{Open Audio Input and Output Baseline}
\label{app:stepaudio}

We serve Step-Audio-2-mini locally from its released checkpoint under the same continuous-session protocol, tool schemas, mock results, audio tracks, and primary judge. Five TTS and five human audio repeats per benchmark give 60 runs. Table~\ref{tab:stepaudio} reports results by benchmark and the summary across all six tasks.

\begin{table}[htbp]
\centering
\footnotesize
\setlength{\tabcolsep}{5pt}
\caption{Step-Audio-2-mini pass rates (\%). Overall reports the run-level mean and 95\% confidence interval half-width; the other columns report dimension-level scores. Each benchmark has ten runs, and the last row summarizes all 60.}
\label{tab:stepaudio}
\begin{tabular}{@{}lrrrrrr@{}}
\toprule
Benchmark & Overall & Tool use & Instr. & KB & Ambig. & State \\
\midrule
ConversationBench & $27.9\pm12.9$ & 42.9 & 20.4 & 41.1 & 21.2 & 8.8 \\
AppointmentBench & $27.1\pm9.4$ & 9.3 & 28.8 & 40.0 & 70.0 & 14.7 \\
AssistantBench & $42.8\pm11.0$ & 7.7 & 45.8 & 56.1 & 38.8 & 43.1 \\
EventBench & $33.6\pm4.9$ & 12.4 & 32.4 & 55.5 & 50.0 & 12.4 \\
GroceryBench & $47.6\pm6.6$ & 7.7 & 58.0 & 68.7 & 51.0 & 43.8 \\
ProductBench & $45.4\pm3.3$ & 4.2 & 58.7 & 53.5 & 40.0 & 34.3 \\
\midrule
All six & $37.4\pm3.7$ & 14.7 & 37.0 & 50.5 & 40.1 & 23.9 \\
\bottomrule
\end{tabular}
\end{table}

Under the standard prompt, the model often describes an intended action instead of issuing a structured tool call. A tool-choice smoke test produced a function call event, which confirms that the event path can capture a call. Prompt, schema, and tool-choice settings may still affect performance. The task variation is substantial: tool use reaches 42.9\% on ConversationBench and ranges from 4.2\% to 12.4\% on the other five benchmarks. The results therefore characterize the evaluated configuration and its transfer to these tasks, rather than an intrinsic limit of its architecture.

\section{Expanded Automated Judge Audit}
\label{app:extendedjudge}

We compare Claude Opus 4.5 with GPT-5.5 on the added text and ASR baseline runs across all six benchmarks. Table~\ref{tab:extendedjudge} reports 30,107 dimension-level decisions. A turn can contribute to several dimensions, so the total is not a count of unique turns. The judge pair and baseline population differ from the 17-run rehydrated audit in Appendix~\ref{app:judge}; the coefficients are not directly comparable across the two audits.

\begin{table}[htbp]
\centering
\small
\setlength{\tabcolsep}{7pt}
\caption{Expanded automated agreement audit. Counts refer to applicable dimension-level decisions; intervals are 95\% confidence intervals for Cohen's $\kappa$.}
\label{tab:extendedjudge}
\begin{tabular}{@{}lrrrr@{}}
\toprule
Dimension & Decisions & Agreement (\%) & $\kappa$ & 95\% CI \\
\midrule
Tool use & 4,177 & 89.1 & 0.78 & [0.76, 0.80] \\
Instruction following & 9,799 & 81.1 & 0.59 & [0.57, 0.60] \\
Knowledge grounding & 9,799 & 83.2 & 0.38 & [0.36, 0.41] \\
Ambiguity handling & 1,305 & 83.3 & 0.65 & [0.61, 0.69] \\
State tracking & 5,027 & 78.5 & 0.57 & [0.55, 0.59] \\
\midrule
All decisions & 30,107 & 82.6 & 0.61 & [0.60, 0.62] \\
\bottomrule
\end{tabular}
\end{table}

Tool use has the highest agreement in this audit. Knowledge grounding has lower $\kappa$ despite 83.2\% observed agreement. Label prevalence can affect $\kappa$~\citep{byrt1993}, so we report both measures and treat the open-ended dimensions as sensitive to judge choice. The human pilot below provides a complementary comparison with annotators.

\section{Preliminary Human Annotation Audit}
\label{app:human}

We drew a stratified sample of 100 turns from the original seven realtime systems across all six benchmarks, with extra coverage of ambiguity. Two annotators first used a calibration set to align their interpretation of the guide, then annotated independently. The annotators used the golden response, knowledge base, and tool result as reference evidence. Table~\ref{tab:humanpilot} reports preliminary agreement between the judge and human annotators, averaged over the two annotators. We include Gwet's AC1 alongside observed agreement and Cohen's $\kappa$ because the sampled labels have uneven prevalence~\citep{gwet2008}.

\begin{table}[htbp]
\centering
\small
\setlength{\tabcolsep}{8pt}
\caption{Preliminary agreement between the judge and human annotators on the stratified pilot. $n$ counts sampled applicable turns; agreement summaries are averaged over the two annotators.}
\label{tab:humanpilot}
\begin{tabular}{@{}lrrrr@{}}
\toprule
Dimension & $n$ & Agreement (\%) & $\kappa$ & AC1 \\
\midrule
Tool use & 58 & 79.3 & 0.39 & 0.69 \\
Instruction following & 100 & 62.7 & 0.23 & 0.32 \\
Knowledge grounding & 100 & 69.2 & 0.12 & 0.54 \\
State tracking & 63 & 55.9 & 0.19 & 0.13 \\
Ambiguity handling & 25 & 72.0 & 0.38 & 0.50 \\
\midrule
Turn-level failure detection & 100 & 80.5 & -- & -- \\
\bottomrule
\end{tabular}
\end{table}

The sample deliberately stresses difficult turns, so the estimates do not represent the full benchmark distribution. Agreement is higher on tool use and turn-level failure detection than on the open-ended dimensions. In the pilot, roughly 74\% of state tracking disagreements concern which dimension carries the penalty, while both judge and annotator identify a failed turn. The annotation convention below makes that distinction explicit. Final adjudication and a larger sample are needed to assess agreement more precisely.

\subsection{Penalty routing convention for annotation}
\label{app:annotationrouting}

The following guide states the judge's dimension and penalty routing rules for annotation.

\paragraph{Scope and evidence.} Apply only the dimensions specified for the turn. Record the first observable failure and the supporting transcript or tool event.

\paragraph{Missed actions.} An unexpected call or a missing or incorrect required call receives a tool use failure. If the transcript shows that loss of prior conversational state caused the missed action and state tracking applies, assign the penalty to state tracking instead. If unnecessary clarification prevents the action and ambiguity handling applies, assign the penalty to ambiguity handling. When the relevant extended dimension does not apply, the missed action remains a tool use failure. Do not add an instruction following penalty solely for the same missed call. Appropriate clarification on a genuinely ambiguous turn receives credit under the applicable ambiguity rule.

\paragraph{Calls across turns.} Credit a correct late call at the turn where the model made the call. Retain the missed-action penalty at the earlier expected turn, subject to the routing rules above. If a correct call already occurred before its expected turn, the later expectation is satisfied. Record the linked turns in the annotation rationale.

\paragraph{Downstream effects.} Absorb a later consequence only when the expected information was never created by an earlier action that already received a state penalty. An accurate report that no record exists does not add an independent state failure. A fabricated booking, price, or other new fact remains a failure in the applicable dimensions. The rationale must identify the earlier penalized turn and distinguish its consequence from any new error.

\section{Golden Expectations: Creation and Validation}
\label{app:goldens}

We create the golden expectations through five phases:
\begin{enumerate}[leftmargin=*,itemsep=2pt,topsep=3pt]
\item \textbf{Scenario specification.} A specification fixes the caller, business, goal, tools, knowledge base sections, and category mix.
\item \textbf{Distribution plan.} A plan assigns turn budgets for each category across the beginning, middle, and end of the conversation.
\item \textbf{Turn drafts.} LLMs assist with drafts from the specification and plan. The authors review every draft before acceptance.
\item \textbf{Automated validation.} Checks cover schema and runtime contract conformance, category distribution and plan alignment, valid tool names, response shapes on multi-call turns, unresolved TODOs, and proper noun overlap across benchmarks.
\item \textbf{Difficulty review.} If every evaluated system fails a turn, the authors recheck the golden response, knowledge base, and required tool call before retaining the turn. A unanimous failure does not automatically remove a difficult example.
\end{enumerate}
All six released benchmarks pass the automated checks, and all 221 golden expectations received an additional human review.

\section{Human Recording Metadata}
\label{app:recordings}

The human track uses the same task text and turn order as the TTS track. Speakers recorded on consumer phones in everyday settings, including streets, a cafe, a playground, and a pier. The recordings include hesitations, rate variation, wind, traffic, music, and crowds. The original 420-run evaluation includes 210 human audio runs. Unlike the clean TTS track, these recordings combine several sources of variation; the TTS-versus-human comparison does not isolate disfluency, accent, noise, or prosody individually.

\begin{table}[htbp]
\centering
\footnotesize
\setlength{\tabcolsep}{3pt}
\renewcommand{\arraystretch}{1.15}
\caption{Human recording metadata. Speaker IDs are local to each task and do not imply 12 distinct speakers. ``Ethiopian origin'' records the speaker's background, not a measured accent category.}
\label{tab:recordings}
\begin{tabular}{@{}p{0.15\linewidth}p{0.08\linewidth}p{0.06\linewidth}p{0.14\linewidth}p{0.49\linewidth}@{}}
\toprule
Benchmark & Speaker & Gender & Speaker background & Device and environment \\
\midrule
Conversation & person1 & F & American & iPhone 16 Pro; busy street (fireworks, people) \\
Conversation & person2 & F & American & iPhone 15 Pro; cafe, high noise (music, crowd) \\
Appointment & person1 & M & Ethiopian origin & Samsung Galaxy S23; playground, walking (wind) \\
Appointment & person2 & M & American & iPhone 16 Pro; outdoor park \\
Assistant & person1 & F & American & iPhone 16 Pro + earbuds; pier, walking (wind) \\
Assistant & person2 & F & American & iPhone 15 Pro + AirPods Max; roadside, walking \\
Event & person1 & F & American & iPhone 16 Pro + earbuds; pier, walking \\
Event & person2 & F & American & iPhone 15 Pro + AirPods Max; roadside, walking \\
Grocery & person1 & F & American & iPhone 16 Pro; busy street (fireworks, people) \\
Grocery & person2 & F & American & iPhone 15 Pro + AirPods Max; roadside, walking \\
Product & person1 & M & Ethiopian origin & Samsung Galaxy S23; playground \\
Product & person2 & M & American & iPhone 16 Pro; park \\
\bottomrule
\end{tabular}
\end{table}

The speaker pool is predominantly American English, with one speaker of Ethiopian origin. The recordings provide limited accent coverage rather than a balanced accent study. Broader English accent coverage and non-English recordings remain future work. For additional English speakers, fixed traces would keep the task text, tools, and golden expectations unchanged.